\documentclass[sigconf]{acmart}
\AtBeginDocument{%
  \microtypesetup{expansion=false}}

\copyrightyear{2026}
\acmYear{2026}
\setcopyright{cc}
\setcctype{by}
\acmConference[MM '26]{Proceedings of the 34th ACM International Conference on Multimedia}{November 10--14, 2026}{Rio de Janeiro, Brazil}
\acmBooktitle{Proceedings of the 34th ACM International Conference on Multimedia (MM '26), November 10--14, 2026, Rio de Janeiro, Brazil}
\acmDOI{10.1145/3767308.3836519}
\acmISBN{979-8-4007-2213-4/2026/11}

\usepackage{algorithm}
\usepackage{algorithmic}
\usepackage{multirow}
\usepackage{enumitem}
\usepackage{subcaption}
\usepackage{xspace}
\usepackage{url}
\begin{document}

\title[Cross-Modal Coherence Attacks for AV Deepfake Detection]{Exploiting Cross-Modal Coherence Shortcuts: Adversarial Attacks on Audio-Visual Deepfake Detection}

\author{Jiawei Liang}
\orcid{0000-0003-1143-6873}
\affiliation[obeypunctuation]{%
  \institution{Shenzhen Campus of Sun Yat-sen University\\}
  \institution{Peng Cheng Laboratory}
  \city{\unskip,~Shenzhen}
  \country{\unskip,~China}
}
\email{liangjw57@mail2.sysu.edu.cn}

\author{Xinle Wang}
\orcid{0009-0001-8280-5165}
\affiliation{%
  \institution{Shenzhen Campus of Sun Yat-sen University}
  \city{Shenzhen}
  \country{China}
}
\email{xinle.wang@bfsu.edu.cn}

\author{Xianghao Jiao}
\orcid{0009-0004-1032-169X}
\affiliation{%
  \institution{Shenzhen Campus of Sun Yat-sen University}
  \city{Shenzhen}
  \country{China}
}
\email{jiaoxh0331@outlook.com}

\author{Xiaochun Cao}
\authornote{Corresponding author.}
\orcid{0000-0001-7141-708X}
\affiliation[obeypunctuation]{%
  \institution{Shenzhen Campus of Sun Yat-sen University\\}
  \institution{Peng Cheng Laboratory}
  \city{\unskip,~Shenzhen}
  \country{\unskip,~China}
}
\email{caoxiaochun@mail.sysu.edu.cn}

\renewcommand{\shortauthors}{Jiawei Liang, Xinle Wang, Xianghao Jiao, and Xiaochun Cao}

\begin{abstract}
Audio-visual (AV) deepfake detectors have become increasingly effective by exploiting temporal coherence between speech and facial motion. In this paper, we show that this strength can also become a shared vulnerability: many AV detectors appear to rely on similar cross-modal synchronization statistics as discriminative cues. Motivated by this observation, we propose a coherence-guided adversarial attack that manipulates alignment priors. Specifically, we construct a local cross-modal alignment distribution from pre-trained AV encoders and characterize it with two complementary terms: expected absolute deviation from the temporal center, which captures off-center synchronization, and alignment entropy, which captures diffuse or uncertain correspondence. We combine these terms into a unified coherence score and optimize it directly to generate bounded joint perturbations on both video and audio. Experiments on FakeAVCeleb show that the proposed method substantially degrades representative AV deepfake detectors while preserving perceptual quality. Beyond attack effectiveness, our results highlight cross-modal coherence as a potential robustness bottleneck in AV deepfake detection.
\end{abstract}



\maketitle

\begin{figure}[t]
  \centering
  \includegraphics[width=0.92\columnwidth]{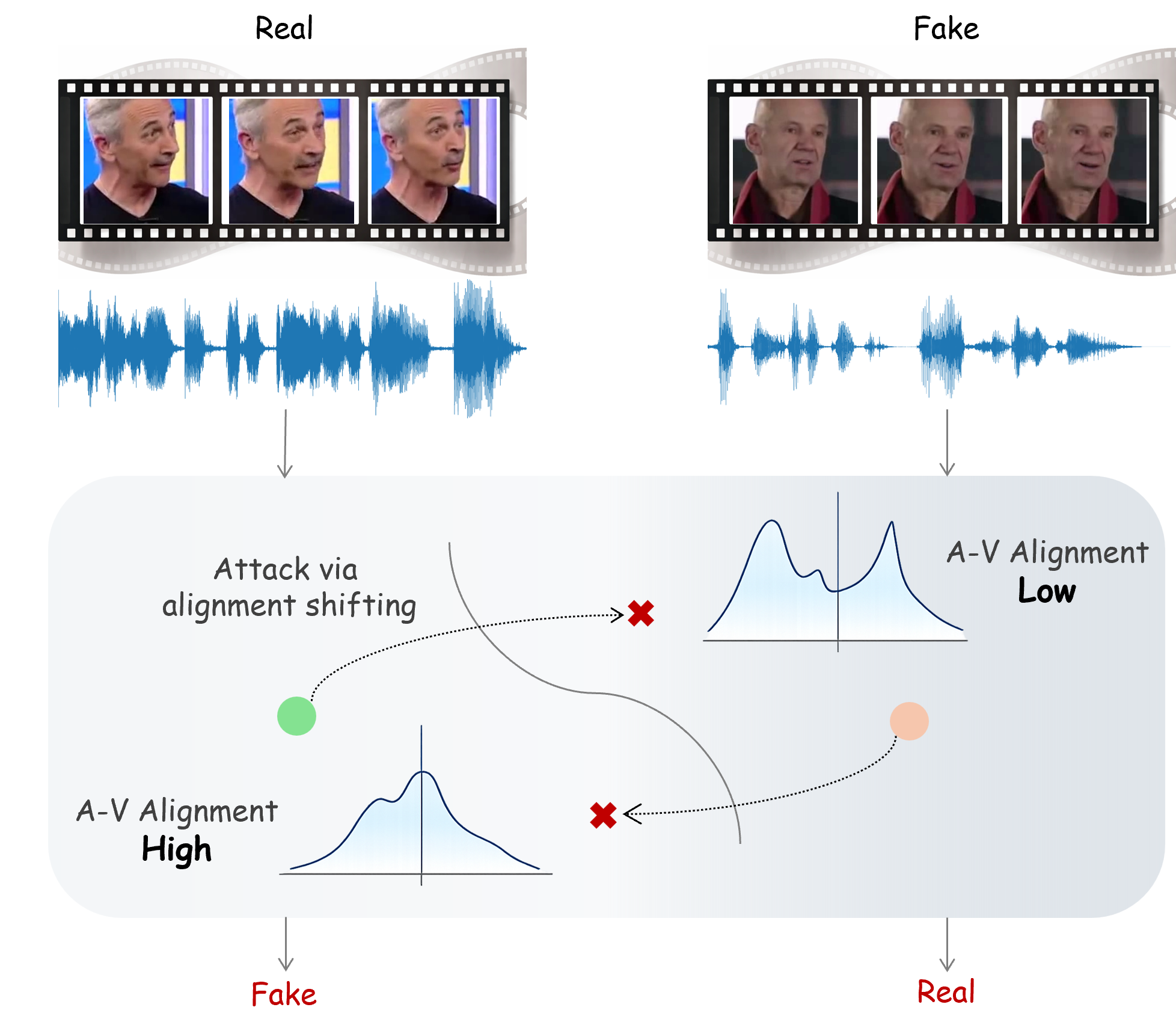}
  \caption{Overview of the proposed coherence-guided attack on audio-visual deepfake detection. The attack reshapes cross-modal coherence to induce misclassification.}
  \Description{A single-column overview figure illustrating the proposed framework for attacking audio-visual deepfake detectors using cross-modal coherence cues.}
  \label{fig:overview}
\end{figure}

\section{Introduction}

Recent progress in generative models has made talking-face synthesis increasingly realistic, intensifying concerns about media authenticity and platform safety \cite{mirsky2021creation,akhtar2023deepfakes,han2024face}. As visible artifacts become less reliable, deepfake detection has gradually shifted from unimodal appearance cues~\cite{rossler2019faceforensics++,larue2023seeable,li2020face} or audio cues~\cite{xie2023learning,xiao2025layer} toward audio-visual (AV) consistency, where speech and lip motion are modeled jointly \cite{khalid2021fakeavceleb,shahzad2023avlipsyncplus}. This transition has improved detection performance, but raises a natural robustness question: if many AV detectors rely on similar synchronization cues, can those cues become an attack surface?

Our study starts from an empirical observation. Across representative AV detectors, authentic videos tend to exhibit cross-modal alignment that is both temporally centered and sharply concentrated, whereas manipulated videos more often induce alignment that is off-center or diffuse. Figure~\ref{fig:prior_statistics} illustrates this trend: fake samples consistently show larger expected absolute deviation from the temporal center and higher alignment entropy than real ones. In other words, many detectors seem to benefit from a common synchronization prior rather than from detector-specific evidence.

These statistical differences suggest that current AV forensic models depend on two complementary properties of cross-modal coherence. The first is \emph{alignment centrality}, namely whether audio-visual correspondence remains close to zero temporal offset. The second is \emph{alignment concentration}, namely whether the correspondence is sharply localized or temporally ambiguous. Recent work shows that alignment signals extracted from pre-trained self-supervised AV encoders can be more robust to dataset shortcuts than conventional supervised classifiers~\cite{smeu2025circumventing}. Yet once such coherence cues become a basis for detection across architectures, they may define a shared vulnerability surface that can be manipulated.

Motivated by this perspective, we propose a coherence-guided adversarial framework built on a cross-modal prior (Fig.~\ref{fig:overview}). We construct a local alignment distribution between visual and audio features using pre-trained AV encoders. We quantify coherence with two complementary terms: expected absolute deviation from the temporal center, which measures how far alignment mass drifts from zero offset, and alignment entropy, which measures whether correspondence is concentrated or uncertain. These terms capture different failure modes of synchronization: a sample may be sharply aligned but shifted away from the center, or centered yet temporally diffuse. Their combination yields a unified coherence score that reflects both centrality and confidence of AV synchronization.

We optimize this coherence score to produce bounded joint perturbations on video and audio, rather than attacking detector logits or other model-specific outputs. A sign-controlled objective unifies fake-to-real evasion and real-to-fake false alarms within the same optimization framework. This formulation is matched to the behavior of AV synchronization itself, exposing cross-modal coherence not only as a powerful detection cue, but also as a potential robustness bottleneck when forensic systems rely on it too heavily.

Our main contributions are summarized as follows:
\begin{itemize}[leftmargin=1.5em]
  \item We show that cross-modal synchronization can serve as an exploitable shortcut in AV deepfake detection, characterized by two complementary properties: alignment centrality and alignment concentration.
  \item We introduce a cross-modal coherence prior derived from pre-trained AV encoders, combining expected absolute deviation from the temporal center and alignment entropy.
  \item We develop a unified coherence-guided adversarial attack under modality-wise $\ell_\infty$ constraints on both video and audio, supporting both fake-to-real evasion and real-to-fake false alarms.
\end{itemize}

\section{Related Work}

\subsection{Deepfake Detection}
Recent synthesis methods have increased the realism of manipulated faces~\cite{zhao2023diffswap,shiohara2023blendface,liu2023fine,luo2025canonswap}. Existing face forgery detectors rely on visual evidence and fall into deepfake artifact detection and blending artifact detection. The former learns to capture forgery traces in the frequency domain, motion patterns, or biometric cues \cite{frank2020leveraging,amerini2019deepfake,li2018ictu,jung2020deepvision,haliassos2021lips}, using architectures such as MesoNet, Xception-based models, and attention-based networks \cite{afchar2018mesonet,chollet2017xception,rossler2019faceforensics++,zhao2021multi,dang2020detection}. The latter improves generalization by synthesizing blended forgeries during training, as exemplified by Face X-ray and SBI \cite{li2020face,shiohara2022detecting}, while other studies explore physiological and temporal cues that are difficult to reproduce \cite{ciftci2019fakecatcher,yan2023ucf,luo2021generalizing,bai2023aunet}. Audio forensic systems instead exploit complementary speech-specific traces~\cite{jung2022aasist,tak2022automatic}. However, visual detectors often generalize poorly across forgery methods and dataset conditions, suggesting a tendency to exploit dataset-specific shortcuts rather than robust authenticity cues \cite{smeu2025circumventing}. This limitation has motivated a shift toward temporal dynamics and cross-modal consistency in multimodal deepfake detection.

\begin{figure}[t]
    \centering
    \begin{subfigure}[t]{0.48\columnwidth}
        \centering
        \includegraphics[width=\linewidth]{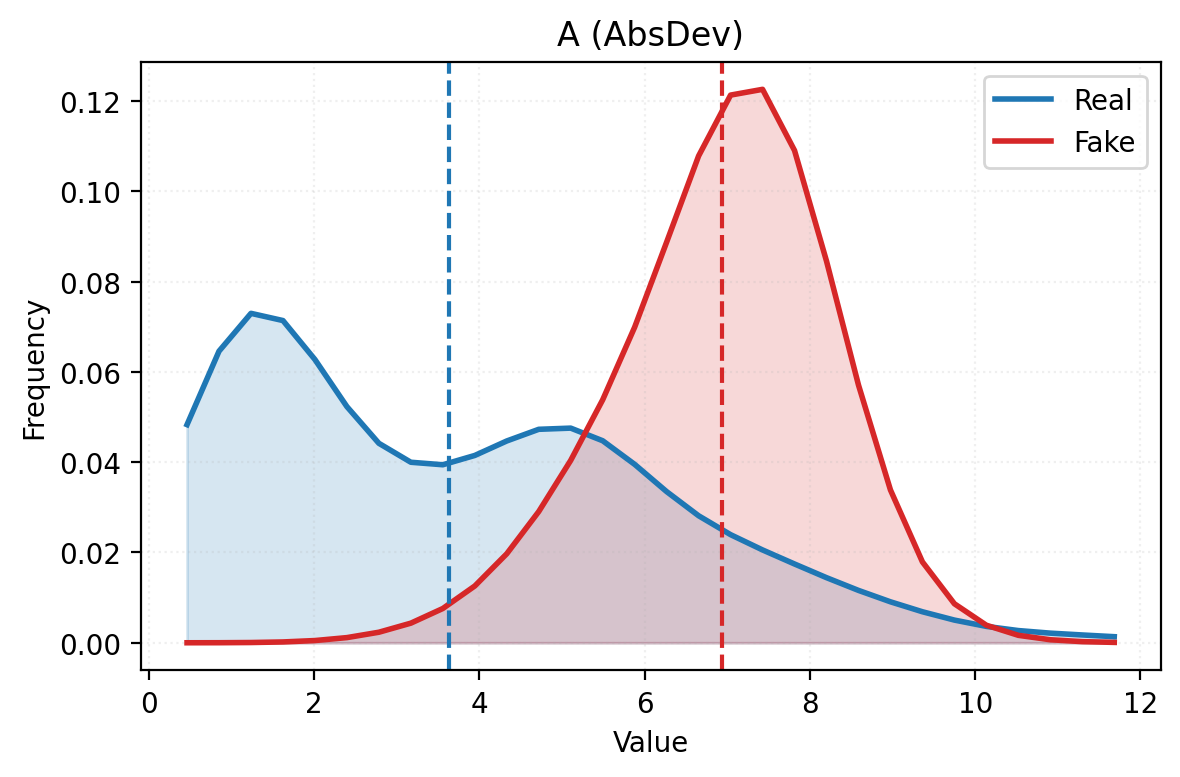}
        \caption{Abs.-dev. prior $A(x)$.}
        \label{fig:absdev-hist}
    \end{subfigure}
    \hfill
    \begin{subfigure}[t]{0.48\columnwidth}
        \centering
        \includegraphics[width=\linewidth]{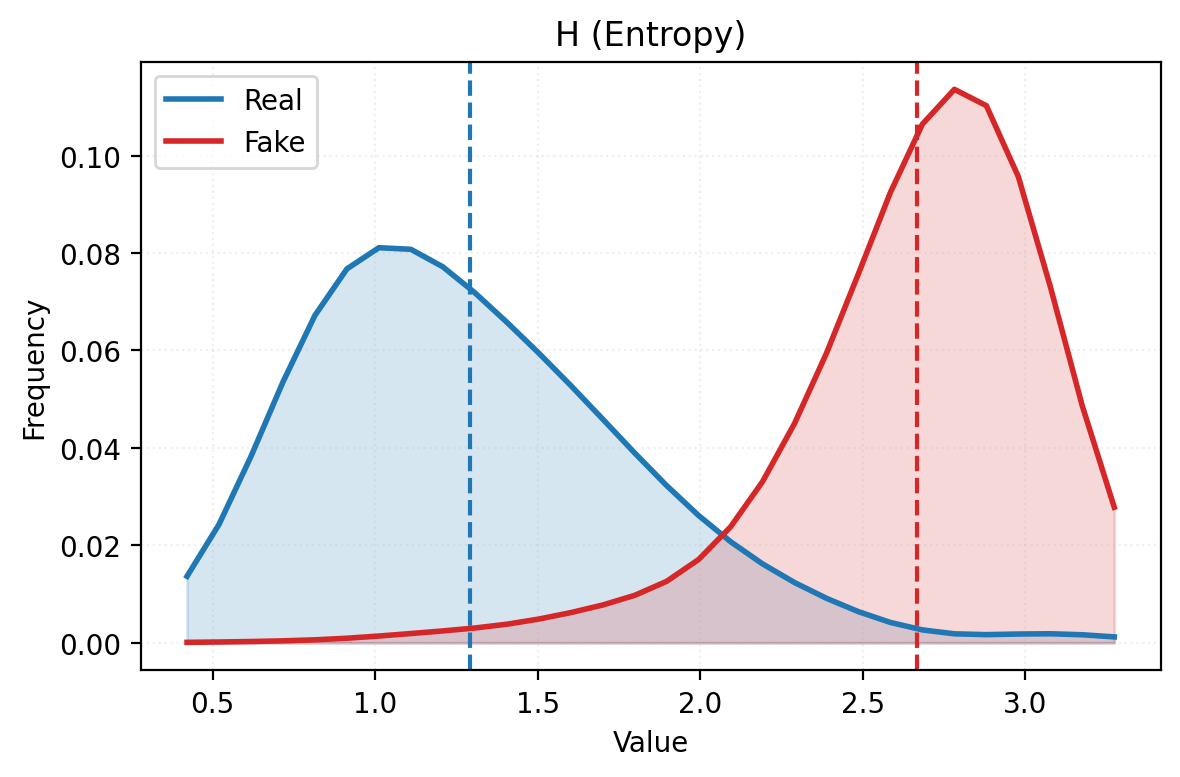}
        \caption{Entropy prior $H(x)$.}
        \label{fig:entropy-hist}
    \end{subfigure}
    \caption{Distributions of the two components in the proposed cross-modal coherence prior. Left: expected absolute deviation from the temporal center. Right: alignment entropy.}
    \Description{Two side-by-side histogram plots summarize the distributions of the proposed priors. The left plot shows the absolute-deviation prior A(x), and the right plot shows the entropy prior H(x).}
    \label{fig:prior_statistics}
\end{figure}

\begin{figure*}[t]
  \centering
  \includegraphics[width=\textwidth]{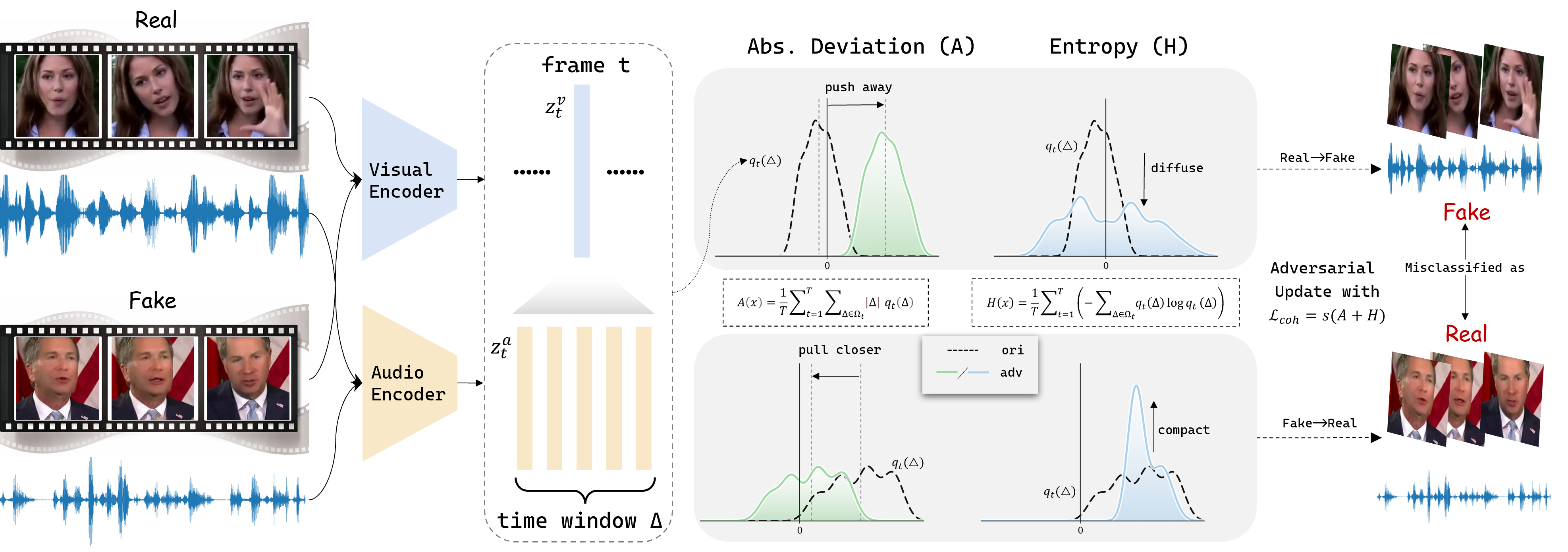}
  \caption{Overview of the coherence-guided attack pipeline. Given an audio-video pair, we extract visual and audio features with pre-trained AV encoders to construct local cross-modal alignment distributions, summarized by two statistics—expected absolute deviation from the temporal center and alignment entropy—into a coherence score. Optimizing this score produces bounded perturbations on both modalities that cause misclassification by the target detector.}
  \Description{A two-column method framework diagram. An input audio-video pair is processed by visual and audio encoders, converted into a local cross-modal alignment distribution, summarized by absolute-deviation and entropy priors, and then used to optimize bounded adversarial perturbations for audio-visual deepfake detection.}
  \label{fig:framework}
\end{figure*}

\subsection{Audio-Visual Alignment and Multimodal Deepfake Detection}
Audio-visual alignment is a cue for authenticity because speech and facial motion are coupled in real videos. SyncNet established a standard framework for speaker-independent audio-video synchronization \cite{chung2017outoftime}, while self-supervised models such as AV-HuBERT further improved synchronization-aware multimodal representations \cite{shi2022avhubert}. These advances shaped multimodal deepfake detection. FakeAVCeleb enabled evaluation of joint audio-video manipulations \cite{khalid2021fakeavceleb}; subsequent methods explored joint AV detection \cite{zhou2021jointav}, anomaly-style modeling \cite{feng2023ssvf}, cross-modal feature fusion \cite{oorloff2024avff}, and self-supervised audio-visual speech representation learning for robust cross-dataset forgery detection \cite{liang2024speechforensics}. Other methods model cross-modal correlations and lip consistency~\cite{hashmi2023avtenet,bohacek2024lost,liu2024lips}. Evidence suggests that alignment signals from pre-trained AV representations can be less sensitive to dataset shortcuts than fully supervised fake/real classifiers \cite{smeu2025circumventing}, indicating that cross-modal coherence is not only a useful detection cue but also a prior for characterizing authenticity.

\subsection{Adversarial Attacks on Deepfake Detection}
Adversarial examples~\cite{goodfellow2015explaining,madry2018towards,liang2025physicalcamouflage,liang2025multiviewcamouflage,liang2025universalcamouflage} have been widely studied in computer vision, but attacks designed specifically for deepfake detection remain comparatively limited. Existing studies show that deepfake detectors can be bypassed in both white-box and black-box settings~\cite{carlini2020evading,liang2025gradientreweighted,liang2022imitateddetectors,liang2024poisonedforgeryface} using perturbations that remain effective under common post-processing operations such as image or video compression, revealing a practical robustness gap in forensic models \cite{hussain2021adversarialdeepfakes}. More recent work, such as StatAttack, improves transferability by minimizing statistical discrepancies between real and fake samples, thereby attacking both spatial-domain and frequency-domain detectors \cite{hou2023evading}. Our method differs from these approaches in that it targets a signal intrinsic to the AV setting: cross-modal coherence between speech and facial motion. By manipulating alignment patterns estimated from pre-trained AV encoders, we attack a synchronization cue that may be shared across multiple AV deepfake detectors rather than tied to a single classifier.

\section{Method}

\subsection{Threat Model}
We consider a restricted gray-box or black-box adversary tailored to practical multimodal forensics. The attacker is assumed to know at most the feature encoder used to construct cross-modal representations, while the target detector's input preprocessing and downstream decision module remain unknown. In particular, adversarial examples are generated solely from the encoder-induced coherence prior defined in Eq.~\eqref{eq:coherence}. This setting better reflects scenarios in which a public or surrogate AV representation model is available but the deployed forensic system is not. It also matches our goal of testing whether coherence manipulation transfers beyond a single backbone. As shown later in Table~\ref{tab:transfer_matrix}, we further evaluate attacks generated from one AV-HuBERT~\cite{shi2022avhubert} variant on detectors built on other variants, providing additional evidence that the vulnerability is not tied to a single representation model.

\subsection{Motivation}
Although AV deepfake detectors differ in architecture and training strategy, many appear to rely on a common cue: \emph{cross-modal temporal coherence} between facial motion and speech. Our empirical analysis reveals two recurring patterns. Real videos typically exhibit concentrated audio-visual alignment, with each visual frame matching audio content within a narrow temporal neighborhood, whereas fake videos induce more diffuse and unstable alignment. Real samples also tend to remain near zero temporal offset, while manipulated samples more often drift away from the temporal center because of synthesis latency, interpolation artifacts, or imperfect retiming.

These trends are quantified in Figure~\ref{fig:prior_statistics}. In particular, fake samples exhibit larger center deviation in $A(x)$ and higher uncertainty in $H(x)$, while real samples remain more centered and concentrated. This suggests that AV detectors may implicitly exploit synchronization statistics as a shortcut for classification. If an attacker can perturb the input to reshape the induced alignment pattern without noticeably degrading perceptual quality, the perturbed sample may appear more ``real-like'' or ``fake-like'' to the detector. Motivated by this observation, we construct a \emph{cross-modal coherence prior} and optimize it directly for adversarial attack generation. The overall pipeline is shown in Figure~\ref{fig:framework}.

\subsection{Cross-Modal Alignment Distribution}
Given an input video $x=(V,A)$, where $V=\{v_t\}_{t=1}^{T}$ denotes the visual stream and $A=\{a_t\}_{t=1}^{T}$ denotes the audio stream, we extract time-synchronous representations using pre-trained encoders:
\begin{equation}
z_t^v = E_v(v_t), \qquad z_t^a = E_a(a_t), \qquad t=1,\dots,T,
\end{equation}
where $E_v$ and $E_a$ are off-the-shelf self-supervised AV encoders. Because these encoders are not optimized for any specific detector, they provide a detector-agnostic representation of semantic audio-visual correspondence. We then $\ell_2$-normalize the features:
\begin{equation}
\bar z_t^v = \frac{z_t^v}{\|z_t^v\|_2}, \qquad
\bar z_t^a = \frac{z_t^a}{\|z_t^a\|_2}.
\end{equation}

For each visual token at time step $t$, we compare it against audio tokens within a local temporal window of radius $r$. Let
\begin{equation}
\Omega_t = \{\Delta \in [-r,r] \mid 1 \le t+\Delta \le T\}
\end{equation}
be the set of valid temporal offsets for frame $t$. The cross-modal similarity at offset $\Delta$ is defined as
\begin{equation}
s_t(\Delta)=\frac{\langle \bar z_t^v,\bar z_{t+\Delta}^a\rangle}{\tau},
\end{equation}
where $\tau>0$ is a temperature parameter. We then normalize the similarities into a probability distribution over temporal offsets:
\begin{equation}
q_t(\Delta)=
\frac{\exp(s_t(\Delta))}
{\sum_{k\in\Omega_t}\exp(s_t(k))}, \qquad \Delta \in \Omega_t.
\label{eq:alignment_dist}
\end{equation}

The distribution $q_t(\Delta)$ characterizes how the $t$-th visual frame aligns with nearby audio content. Importantly, the normalization is local: $q_t(\Delta)$ is computed only over offsets in $\Omega_t$ rather than over all $T$ time steps. In practice, this is implemented by applying a temporal-window mask to the pairwise similarity matrix and then performing a row-wise softmax over valid entries. A sharply peaked distribution near zero indicates strong and temporally consistent correspondence, whereas a diffuse or off-center distribution suggests weakened or displaced synchronization.

We adopt this local, frame-conditioned formulation for two reasons. First, talking-face manipulations usually introduce synchronization errors within a limited temporal neighborhood rather than across the entire sequence, so restricting the support to $\Omega_t$ yields a more faithful model of practical AV mismatch. Second, using visual frames as anchors makes the alignment distribution naturally compatible with facial-motion analysis, which is where temporal inconsistency is often most visible in forged videos. This design also keeps the representation detector-agnostic, allowing the resulting alignment statistics to transfer across downstream forensic models.

\subsection{Cross-Modal Coherence Prior}
The alignment distribution in Eq.~\eqref{eq:alignment_dist} captures two properties that are particularly relevant to AV deepfake detection: whether alignment remains close to the temporal center, and whether the correspondence is concentrated rather than ambiguous. We therefore define a two-term coherence prior that explicitly measures these two aspects.

\paragraph{Expected Absolute Deviation from Center.}
A reliable AV sample should align near zero offset, since authentic speech and facial motion are usually synchronized up to minor recording jitter. Under manipulation, however, the alignment mass often drifts away from the center even when no single dominant offset emerges. To capture this effect, we measure the expected absolute deviation from zero:
\begin{equation}
A(x)=
\frac{1}{T}\sum_{t=1}^{T}
\sum_{\Delta\in\Omega_t} |\Delta|\, q_t(\Delta).
\label{eq:absdev}
\end{equation}
A smaller $A(x)$ indicates that most alignment evidence remains close to the temporal center, whereas a larger $A(x)$ suggests that cross-modal correspondence is displaced toward off-center offsets. Compared with band-based alternatives, this definition provides a smooth characterization of center deviation.

\paragraph{Alignment Entropy.}
Besides centrality, AV detectors are also sensitive to whether the alignment is \emph{confident}. In real videos, facial motion usually matches speech within a narrow set of candidate offsets, producing a concentrated alignment pattern. By contrast, manipulated videos yield ambiguous or inconsistent cross-modal evidence, which manifests as a flatter distribution. We therefore quantify frame-wise concentration using the average entropy:
\begin{equation}
H(x)=
\frac{1}{T}\sum_{t=1}^{T}
\left(
-\sum_{\Delta\in\Omega_t} q_t(\Delta)\log q_t(\Delta)
\right).
\label{eq:entropy}
\end{equation}
A low $H(x)$ corresponds to sharp and localized correspondence, while a high $H(x)$ reflects diffuse and unstable alignment. Importantly, $H(x)$ complements $A(x)$: a distribution may remain sharp yet shift away from the center, in which case the entropy stays low while the deviation becomes large.

\paragraph{Unified Coherence Score.}
We combine the two terms into a unified cross-modal coherence score:
\begin{equation}
C(x)= -A(x)- H(x),
\label{eq:coherence}
\end{equation}
A higher coherence score indicates more real-like synchronization, namely alignment that is both centered and sharply concentrated.

\subsection{Coherence-Guided Adversarial Noise}
Let $y\in\{0,1\}$ denote the ground-truth label, where $y=1$ indicates a fake sample and $y=0$ indicates a real one. To unify fake-to-real evasion and real-to-fake false alarms in a single formulation, we define the attack sign
\begin{equation}
s = 2y-1 \in \{-1,+1\},
\end{equation}
where $s=+1$ corresponds to fake-to-real attacks and $s=-1$ corresponds to real-to-fake attacks.

We perturb both the video and audio streams. The adversarial example is defined as
\begin{equation}
\begin{aligned}
x^{\mathrm{adv}}&=(V^{\mathrm{adv}},A^{\mathrm{adv}}), \\
V^{\mathrm{adv}}&=\Pi_{\mathcal{V}}(V+\delta^v), \\
A^{\mathrm{adv}}&=\Pi_{\mathcal{A}}(A+\delta^a),
\end{aligned}
\label{eq:xadv}
\end{equation}
where $\delta^v$ and $\delta^a$ denote the video and audio perturbations, and $\Pi_{\mathcal{V}}(\cdot)$ and $\Pi_{\mathcal{A}}(\cdot)$ project each modality back to its valid input range. The perturbations satisfy modality-wise $\ell_\infty$ constraints:
\begin{equation}
\|\delta^v\|_\infty \le \epsilon_v, \qquad
\|\delta^a\|_\infty \le \epsilon_a.
\label{eq:eps}
\end{equation}

We optimize the perturbations solely through the coherence prior. The attack objective is
\begin{equation}
\mathcal{L}_{\mathrm{coh}}
=
-s\, C(x^{\mathrm{adv}}),
\label{eq:atk_loss}
\end{equation}
and the optimal perturbations are obtained by
\begin{equation}
\left(\delta^{v\star},\delta^{a\star}\right)
=
\arg\min_{\|\delta^v\|_\infty \le \epsilon_v,\ \|\delta^a\|_\infty \le \epsilon_a}
\mathcal{L}_{\mathrm{coh}}.
\label{eq:opt}
\end{equation}

In this formulation, the coherence term alone shapes the perturbation in AV feature space. For fake-to-real attacks, maximizing $C(x^{\mathrm{adv}})$ encourages the perturbed sample to exhibit more centered and concentrated alignment. For real-to-fake attacks, minimizing $C(x^{\mathrm{adv}})$ suppresses the same coherence cues. Because the objective is differentiable with respect to both video pixels and audio waveform samples, it can be optimized efficiently using iterative sign-gradient updates.

\begin{algorithm}[t]
\caption{Optimization procedure for the proposed coherence-guided attack.}
\label{alg:attack}
\begin{algorithmic}[1]
\REQUIRE sample $(x,y)$ with $x=(V,A)$, encoders $E_v,E_a$, budgets $\epsilon_v,\epsilon_a$, step sizes $\alpha_v,\alpha_a$, steps $K$, temporal radius $r$, temperature $\tau$
\ENSURE adversarial sample $x^{\mathrm{adv}}=(V^{\mathrm{adv}},A^{\mathrm{adv}})$
\STATE Initialize perturbations $\delta_0^v \gets 0$ and $\delta_0^a \gets 0$
\STATE Set attack sign $s \gets 2y - 1$
\FOR{$k = 0,1,\dots,K-1$}
    \STATE $V_k^{\mathrm{adv}} \gets \Pi_{\mathcal{V}}(V + \delta_k^v)$ and $A_k^{\mathrm{adv}} \gets \Pi_{\mathcal{A}}(A + \delta_k^a)$
    \STATE Extract $\{z_t^v\}_{t=1}^{T}$ from $V_k^{\mathrm{adv}}$ using $E_v$
    \STATE Extract $\{z_t^a\}_{t=1}^{T}$ from $A_k^{\mathrm{adv}}$ using $E_a$
    \STATE Normalize features to obtain $\{\bar z_t^v\}_{t=1}^{T}$ and $\{\bar z_t^a\}_{t=1}^{T}$
    \STATE Form the similarity matrix $S \in \mathbb{R}^{T\times T}$ with $S_{t,j}=\langle \bar z_t^v,\bar z_j^a\rangle/\tau$
    \STATE Apply a temporal-window mask to $S$ and obtain $q_t(\Delta)$ by row-wise softmax over $\{S_{t,t+\Delta}\}_{\Delta\in\Omega_t}$
    \STATE Compute $A(x^{\mathrm{adv}})$ using Eq.~\eqref{eq:absdev}
    \STATE Compute $H(x^{\mathrm{adv}})$ using Eq.~\eqref{eq:entropy}
    \STATE Compute $C(x^{\mathrm{adv}})$ using Eq.~\eqref{eq:coherence}
    \STATE Compute $\mathcal{L}_{\mathrm{coh}}=-s\, C(x^{\mathrm{adv}})$
    \STATE $\delta_{k+1}^v \gets \Pi_{\|\delta^v\|_\infty \le \epsilon_v}\!\left(\delta_k^v-\alpha_v\, \mathrm{sign}(\nabla_{\delta^v} \mathcal{L}_{\mathrm{coh}})\right)$
    \STATE $\delta_{k+1}^a \gets \Pi_{\|\delta^a\|_\infty \le \epsilon_a}\!\left(\delta_k^a-\alpha_a\, \mathrm{sign}(\nabla_{\delta^a} \mathcal{L}_{\mathrm{coh}})\right)$
\ENDFOR
\STATE $V^{\mathrm{adv}} \gets \Pi_{\mathcal{V}}(V+\delta_K^v)$ and $A^{\mathrm{adv}} \gets \Pi_{\mathcal{A}}(A+\delta_K^a)$
\RETURN $x^{\mathrm{adv}}=(V^{\mathrm{adv}},A^{\mathrm{adv}})$
\end{algorithmic}
\end{algorithm}

\subsection{Optimization Procedure}
Algorithm~\ref{alg:attack} summarizes the optimization procedure. At each iteration, we update the video and audio perturbations, recompute the alignment distribution with the AV encoders, evaluate the coherence prior, and refine the perturbations by sign-gradient steps within their respective $\ell_\infty$ balls.

\section{Experiments}
\subsection{Experimental Setup}
We evaluate whether the coherence-guided attack degrades diverse AV detectors, benefits from joint rather than unimodal perturbations, and transfers across backbone variants.

\paragraph{Dataset and evaluation protocol.}
We conduct experiments on FakeAVCeleb \cite{khalid2021fakeavceleb}, a multimodal deepfake benchmark containing both unimodal and joint audio-video manipulations. Following the benchmark partition used in our tables, we report performance on RVFA, FVRA-WL, and three FVFA subsets. Here RVFA contains real-video/fake-audio pairs, FVRA-WL contains fake-video/real-audio pairs, and FVFA-* denotes jointly manipulated pairs produced by different synthesis pipelines. This breakdown is important because cross-modal coherence can be distorted differently depending on which modality is forged.

\paragraph{Target detectors.}
We evaluate five representative AV detectors: AVAD~\cite{feng2023ssvf}, AVH-Align (sup)~\cite{smeu2025circumventing}, AVH-Align (unsup)~\cite{smeu2025circumventing}, AVFF~\cite{oorloff2024avff}, and SpeechForensics~\cite{liang2024speechforensics}. Together they cover joint AV detection \cite{zhou2021jointav}, anomaly-style AV reasoning \cite{feng2023ssvf}, audio-visual feature fusion \cite{oorloff2024avff}, and AV-HuBERT-based alignment models \cite{shi2022avhubert,shahzad2023avlipsyncplus,smeu2025circumventing}. This diversity allows us to test whether the proposed coherence objective attacks a shared multimodal shortcut rather than the decision boundary of a single architecture.

\begin{table*}[t]
  \caption{Attack performance against five target detectors. $\Delta$ denotes the performance drop from clean to adversarial evaluation, and larger values indicate stronger attacks.}
  \label{tab:main_results}
  \centering
  \small
  \resizebox{\textwidth}{!}{
  \begin{tabular}{ll*{12}{c}}
    \toprule
    \multicolumn{2}{c}{\multirow{3}{*}{Method}}  & \multicolumn{12}{c}{Category} \\
    \cmidrule(lr){3-14}
    & & \multicolumn{2}{c}{RVFA} & \multicolumn{2}{c}{FVRA-WL} & \multicolumn{2}{c}{FVFA-FS} & \multicolumn{2}{c}{FVFA-GAN} & \multicolumn{2}{c}{FVFA-WL} & \multicolumn{2}{c}{AVG} \\
    \cmidrule(lr){3-4}\cmidrule(lr){5-6}\cmidrule(lr){7-8}\cmidrule(lr){9-10}\cmidrule(lr){11-12}\cmidrule(lr){13-14}
    & & AP & AUC & AP & AUC & AP & AUC & AP & AUC & AP & AUC & AP & AUC \\
    \midrule
    \multirow{3}{*}{AVAD~\cite{feng2023ssvf}} 
      & Clean  & 0.600 & 0.620 & 0.918 & 0.931 & 0.934 & 0.936 & 0.941 & 0.952 & 0.930 & 0.931 & 0.865 & 0.874 \\
      & Adv    & 0.486 & 0.523 & 0.826 & 0.825 & 0.823 & 0.847 & 0.857 & 0.834 & 0.823 & 0.837 & 0.759 & 0.783 \\
      & $\Delta$ & 0.114 & 0.097 & 0.092 & 0.106 & 0.111 & 0.089 & 0.084 & 0.118 & 0.107 & 0.094 & 0.106 & 0.091 \\
    \midrule
    \multirow{3}{*}{\shortstack{AVH-Align\\(sup)}~\cite{smeu2025circumventing}} 
      & Clean  & 0.719 & 0.680 & 0.993 & 0.992 & 0.998 & 0.997 & 0.999 & 0.999 & 1.000 & 1.000 & 0.941 & 0.934 \\
      & Adv    & 0.414 & 0.402 & 0.842 & 0.826 & 0.875 & 0.860 & 0.933 & 0.920 & 0.926 & 0.912 & 0.797 & 0.784 \\
      & $\Delta$ & 0.305 & 0.278 & 0.151 & 0.166 & 0.123 & 0.137 & 0.066 & 0.079 & 0.074 & 0.088 & 0.144 & 0.150 \\
    \midrule
    \multirow{3}{*}{\shortstack{AVH-Align\\(Unsup)}~\cite{smeu2025circumventing}} 
      & Clean  & 0.999 & 0.999 & 0.951 & 0.969 & 0.939 & 0.968 & 0.924 & 0.963 & 0.944 & 0.974 & 0.952 & 0.975 \\
      & Adv    & 0.942 & 0.938 & 0.354 & 0.231 & 0.342 & 0.184 & 0.335 & 0.149 & 0.349 & 0.210 & 0.465 & 0.342 \\
      & $\Delta$ & 0.057 & 0.061 & 0.596 & 0.738 & 0.597 & 0.784 & 0.589 & 0.815 & 0.595 & 0.763 & 0.487 & 0.632 \\
    \midrule
    \multirow{3}{*}{AVFF~\cite{oorloff2024avff}} 
      & Clean  & 1.000 & 1.000 & 0.998 & 0.997 & 1.000 & 1.000 & 1.000 & 1.000 & 1.000 & 1.000 & 1.000 & 0.999 \\
      & Adv    & 0.493 & 0.470 & 0.587 & 0.590 & 0.887 & 0.912 & 0.775 & 0.799 & 0.637 & 0.649 & 0.676 & 0.684 \\
      & $\Delta$ & 0.507 & 0.530 & 0.411 & 0.407 & 0.113 & 0.088 & 0.225 & 0.201 & 0.363 & 0.351 & 0.324 & 0.315 \\
    \midrule 
    \multirow{3}{*}{SpeechForensics~\cite{liang2024speechforensics}} 
      & Clean  & 0.999 & 0.999 & 0.998 & 0.998 & 0.997 & 0.997 & 0.998 & 0.998 & 0.999 & 0.999 & 0.998 & 0.998 \\
      & Adv    & 0.484 & 0.419 & 0.314 & 0.055 & 0.321 & 0.093 & 0.317 & 0.074 & 0.322 & 0.103 & 0.352 & 0.149 \\
      & $\Delta$ & 0.514 & 0.580 & 0.684 & 0.943 & 0.677 & 0.904 & 0.681 & 0.924 & 0.676 & 0.896 & 0.646 & 0.849 \\
    \bottomrule
  \end{tabular}}
\end{table*}

  \begin{table*}[t]
    \caption{Effect of perturbation modality on attack strength. A, V, and AV denote audio-only, video-only, and joint audio-visual perturbations, respectively.}
    \label{tab:modal_results_template}
    \centering
    \small
    \resizebox{\textwidth}{!}{
    \begin{tabular}{c*{12}{c}}
      \toprule
      \multirow{3}{*}{Modality} & \multicolumn{12}{c}{Category} \\
      \cmidrule(lr){2-13}
      & \multicolumn{2}{c}{RVFA} & \multicolumn{2}{c}{FVRA-WL} & \multicolumn{2}{c}{FVFA-FS} & \multicolumn{2}{c}{FVFA-GAN} & \multicolumn{2}{c}{FVFA-WL} & \multicolumn{2}{c}{AVG} \\
      \cmidrule(lr){2-3}\cmidrule(lr){4-5}\cmidrule(lr){6-7}\cmidrule(lr){8-9}\cmidrule(lr){10-11}\cmidrule(lr){12-13}
      & $\Delta$AP $\uparrow$ & $\Delta$AUC $\uparrow$ & $\Delta$AP $\uparrow$ & $\Delta$AUC $\uparrow$ & $\Delta$AP $\uparrow$ & $\Delta$AUC $\uparrow$ & $\Delta$AP $\uparrow$ & $\Delta$AUC $\uparrow$ & $\Delta$AP $\uparrow$ & $\Delta$AUC $\uparrow$ & $\Delta$AP $\uparrow$ & $\Delta$AUC $\uparrow$ \\
      \midrule
      A & 0.118 & 0.152 & 0.331 & 0.355 & 0.256 & 0.354 & 0.236 & 0.332 & 0.227 & 0.313 & 0.234 & 0.301  \\
      V & 0.263 & 0.249 & 0.616 & 0.706 & 0.630 & 0.749 & 0.625 & 0.745 & 0.604 & 0.697 & 0.548 & 0.629 \\
      AV & 0.514 & 0.580 & 0.684 & 0.943 & 0.677 & 0.904 & 0.681 & 0.924 & 0.676 & 0.896 & 0.646 & 0.849 \\
      \bottomrule
    \end{tabular}}
  \end{table*}

\paragraph{Metrics and attack setting.}
For each target model, we report average precision (AP) and area under the ROC curve (AUC) on clean and adversarial inputs. We define $\Delta$ as the absolute drop from clean to adversarial evaluation, so larger values indicate a stronger attack. Unless otherwise noted, adversarial perturbations are generated on the AV-HuBERT~\cite{shi2022avhubert} PT-L-L3V2 encoder by optimizing Eq.~\eqref{eq:atk_loss} under modality-wise $\ell_\infty$ constraints using iterative sign-gradient updates. During attack generation, we only use the surrogate AV encoder and the input sample. We set the perturbation budgets to $\epsilon_v=2/255 \approx 0.008$ for video and $\epsilon_a=0.008$ for audio. The default attack uses $K=3$ steps with step sizes $\alpha_v=\alpha_a=0.008/3$, temporal window radius $r=15$, and temperature $\tau=0.07$. In implementation, the visual perturbation is applied to a mouth-centered facial crop, while the audio perturbation is optimized on the full waveform. For fake samples, the objective increases coherence to induce fake-to-real evasion; for real samples, it decreases coherence to induce false alarms. Table~\ref{tab:main_results} reports the default joint AV attack, Table~\ref{tab:modal_results_template} isolates perturbation modality, Table~\ref{tab:transfer_matrix} studies transfer across backbone variants, and Table~\ref{tab:ablation_study} evaluates the contribution of the two prior terms.

\subsection{Main Results}

Table~\ref{tab:main_results} shows that the proposed coherence-guided attack substantially degrades all five detectors, despite never optimizing detector logits directly. Averaged over categories, the largest drop is observed on SpeechForensics~\cite{liang2024speechforensics}, with $\Delta$AP$=0.646$ and $\Delta$AUC$=0.849$. AVH-Align (unsup)~\cite{smeu2025circumventing} is the next most affected target, with average drops of $0.487$ AP and $0.632$ AUC. Even detectors that are nearly saturated on clean inputs, such as AVFF~\cite{oorloff2024avff} and SpeechForensics~\cite{liang2024speechforensics}, lose a large fraction of their discriminative power under attack. This result supports our central hypothesis that cross-modal coherence can act as a shared vulnerability across diverse AV forensic models.

The category-wise breakdown is also informative. For AVH-Align (unsup)~\cite{smeu2025circumventing}, the attack is especially strong on FVRA-WL and the three FVFA subsets, where $\Delta$AP stays around $0.59$--$0.60$ and $\Delta$AUC reaches $0.738$--$0.815$, but is much smaller on RVFA. A similar, though less pronounced, pattern appears for AVFF~\cite{oorloff2024avff}. Across detectors, stronger transfer tends to occur for synchronization-sensitive models closer to the surrogate representation, whereas larger representation gaps weaken transfer. One plausible interpretation of the category difference is that visual manipulation provides an additional route for changing the targeted AV coherence cue, whereas RVFA retains real facial motion. SpeechForensics~\cite{liang2024speechforensics} is heavily degraded in every category, indicating that the proposed prior is not tied to a single manipulation type.

\subsection{Effect of Perturbation Modality}

To validate the multimodal formulation in Eq.~\eqref{eq:opt}, we compare audio-only (A), video-only (V), and joint audio-visual (AV) perturbations against SpeechForensics~\cite{liang2024speechforensics}. Table~\ref{tab:modal_results_template} shows a consistent ordering, AV $>$ V $>$ A, across every category. On average, joint perturbation achieves $\Delta$AP$=0.646$ and $\Delta$AUC$=0.849$, compared with $0.548/0.629$ for video-only and only $0.234/0.301$ for audio-only perturbation. The gain from AV over V is pronounced on RVFA, where $\Delta$AUC rises from $0.249$ to $0.580$. These results show that coherence is most effectively manipulated when both modalities are optimized together, supporting the design of the joint AV attack.
This ranking is consistent with the structure of the proposed prior. Because $A(x)$ and $H(x)$ are defined on cross-modal alignment distributions, perturbing a single stream affects coherence only indirectly. Joint perturbation allows the optimizer to manipulate temporal centrality and alignment sharpness simultaneously, directly targeting the quantities measured by the prior. The weaker performance of audio-only perturbation further suggests that visual evidence is the more effective entry point for disrupting AV synchronization cues in the evaluated detectors.
This observation also motivates the transfer study in the next subsection: if coherence is manipulated at the representation level, the resulting perturbations should remain effective beyond a single backbone variant.

\begin{table*}[t]
\centering
\caption{Transferability of coherence-guided adversarial examples across AV-HuBERT~\cite{shi2022avhubert} variants. Rows denote the source model used to generate adversarial examples, and columns denote the target model under attack.}
\label{tab:transfer_matrix}
\setlength{\tabcolsep}{4pt}
\small
\resizebox{\textwidth}{!}{%
\begin{tabular}{l*{12}{c}}
\toprule
\multirow{2}{*}{Source $\backslash$ Target} 
& \multicolumn{2}{c}{PT-B-L3} 
& \multicolumn{2}{c}{PT-L-L3} 
& \multicolumn{2}{c}{PT-B-L3V2} 
& \multicolumn{2}{c}{PT-L-L3V2} 
& \multicolumn{2}{c}{FT-B-L3V2} 
& \multicolumn{2}{c}{FT-L-L3V2} \\
\cmidrule(lr){2-3}\cmidrule(lr){4-5}\cmidrule(lr){6-7}\cmidrule(lr){8-9}\cmidrule(lr){10-11}\cmidrule(lr){12-13}
& $\Delta$AP $\uparrow$ & $\Delta$AUC $\uparrow$
& $\Delta$AP $\uparrow$ & $\Delta$AUC $\uparrow$
& $\Delta$AP $\uparrow$ & $\Delta$AUC $\uparrow$
& $\Delta$AP $\uparrow$ & $\Delta$AUC $\uparrow$
& $\Delta$AP $\uparrow$ & $\Delta$AUC $\uparrow$
& $\Delta$AP $\uparrow$ & $\Delta$AUC $\uparrow$ \\
\midrule
PT-B-L3   & 0.840 & 0.943 & 0.806 & 0.722 & 0.780 & 0.479 & 0.539 & 0.239 & 0.769 & 0.412 & 0.563 & 0.209 \\
PT-L-L3   & 0.811 & 0.642 & 0.822 & 0.921 & 0.632 & 0.319 & 0.409 & 0.167 & 0.579 & 0.266 & 0.375 & 0.131 \\
PT-B-L3V2 & 0.797 & 0.564 & 0.757 & 0.494 & 0.893 & 0.960 & 0.752 & 0.404 & 0.843 & 0.559 & 0.716 & 0.354 \\
PT-L-L3V2 & 0.773 & 0.497 & 0.740 & 0.459 & 0.837 & 0.572 & 0.897 & 0.856 & 0.810 & 0.503 & 0.792 & 0.469 \\
FT-B-L3V2 & 0.815 & 0.658 & 0.786 & 0.590 & 0.876 & 0.739 & 0.816 & 0.521 & 0.902 & 0.977 & 0.856 & 0.601 \\
FT-L-L3V2 & 0.802 & 0.591 & 0.770 & 0.519 & 0.856 & 0.639 & 0.849 & 0.602 & 0.878 & 0.700 & 0.903 & 0.947 \\
\bottomrule
\end{tabular}
}
\end{table*}

\subsection{Transferability Across Backbone Variants}

Table~\ref{tab:transfer_matrix} evaluates whether adversarial examples generated from one AV-HuBERT~\cite{shi2022avhubert} variant transfer to others when attacking SpeechForensics~\cite{liang2024speechforensics}. As expected, the diagonal entries are strongest because the source and target share the same representation. Moreover, the off-diagonal entries remain substantial, especially within the same model family or feature version. For example, samples generated on PT-B-L3 still reduce PT-L-L3 by $0.806$ AP and $0.722$ AUC, while attacks crafted on FT-B-L3V2 transfer to PT-B-L3V2 with $0.876$ AP and $0.739$ AUC degradation. Transfer weakens when both scale and version change simultaneously, but the attack still causes non-trivial degradation in most cases. This pattern suggests that the coherence prior captures a representation-level shortcut shared within the AV-HuBERT~\cite{shi2022avhubert} detector family rather than idiosyncratic gradients of a single model.

Another notable observation is that transfer remains strong even when the source and target differ in supervision regime. In other words, adversarial examples crafted on pre-trained variants still harm fine-tuned variants, and vice versa. This suggests that the manipulated coherence patterns persist across related AV feature spaces and are not tied to a single implementation choice.

\subsection{Comparison with White-Box Attacks}
\begin{figure}[t]
    \centering
    \begin{subfigure}[t]{0.49\columnwidth}
        \centering
        \includegraphics[width=\linewidth]{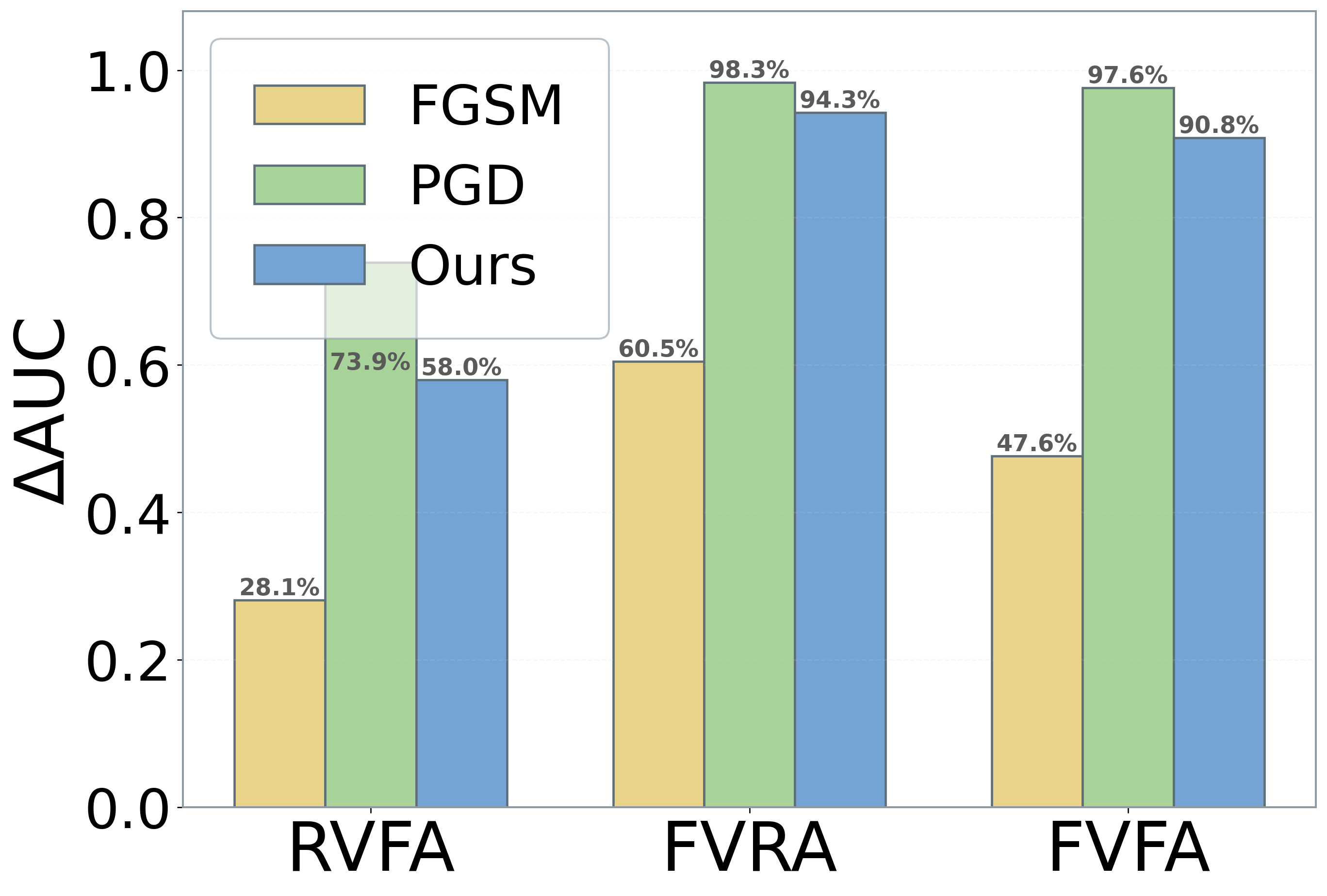}
        \caption{SpeechForensics}
        \label{fig:whitebox-speechforensics}
    \end{subfigure}
    \hfill
    \begin{subfigure}[t]{0.49\columnwidth}
        \centering
        \includegraphics[width=\linewidth]{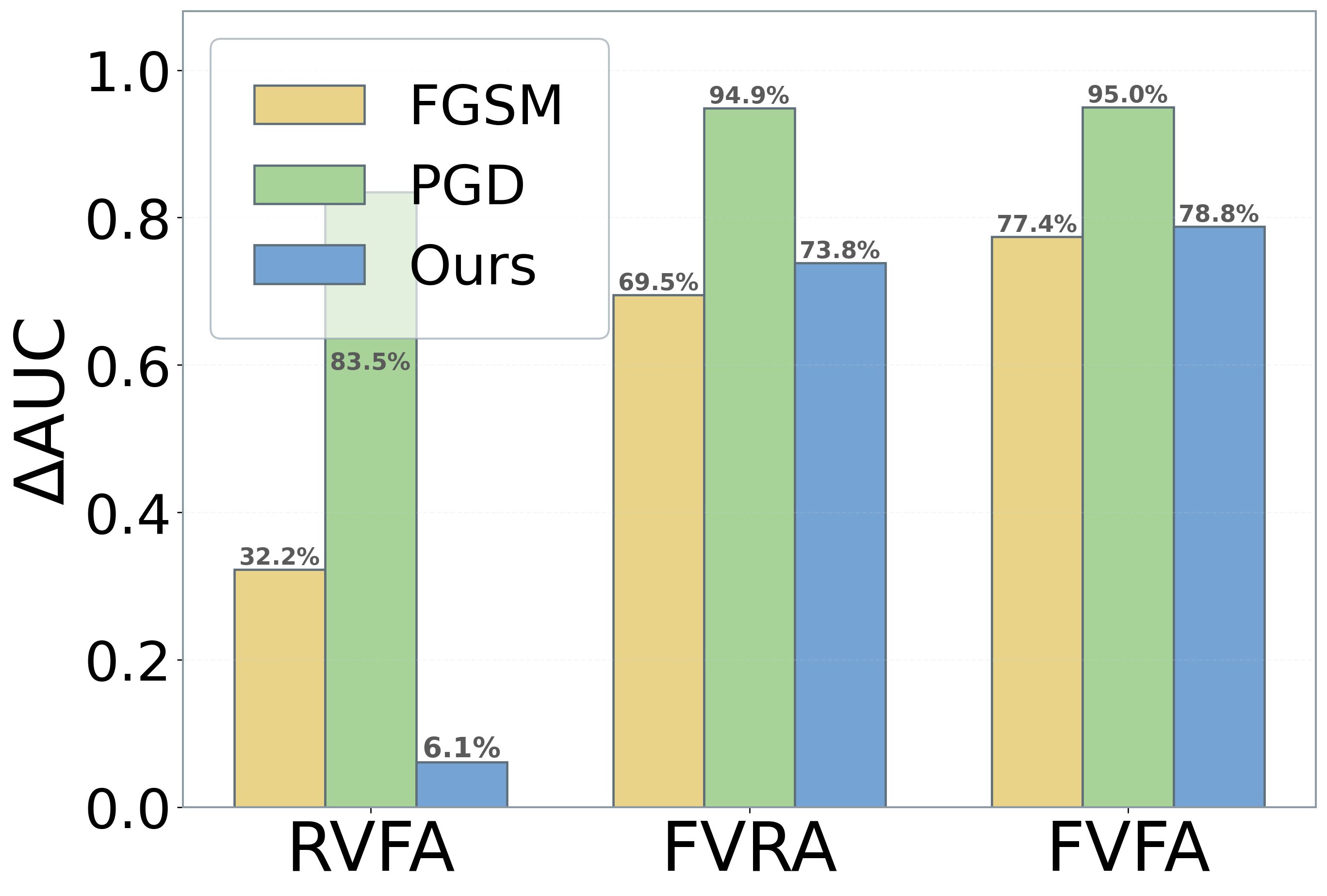}
        \caption{AVH-Align}
        \label{fig:whitebox-avhalign}
    \end{subfigure}
    \caption{Comparison with standard white-box attacks. FGSM and PGD assume full access to the target model, while our method relies only on the coherence prior.}
    \Description{Two bar charts placed side by side within a single column, comparing FGSM, PGD, and the proposed method on SpeechForensics and AVH-Align across RVFA, aggregated FVFA, and FVRA-WL using delta AUC as the metric.}
    \label{fig:whitebox-comparison}
\end{figure}

We also compare our method with standard white-box attacks on SpeechForensics~\cite{liang2024speechforensics} and AVH-Align~\cite{smeu2025circumventing}. FGSM~\cite{goodfellow2015explaining} and PGD~\cite{madry2018towards} optimize perturbations with full access to model parameters and gradients, whereas our method still relies only on the coherence objective. Figure~\ref{fig:whitebox-comparison} reports category-wise $\Delta$AUC on RVFA, aggregated FVFA, and FVRA. Our method remains competitive with these white-box attacks on both detectors and is consistently stronger than FGSM~\cite{goodfellow2015explaining} in most cases. This result further indicates that the proposed coherence prior captures a meaningful vulnerability signal that may be shared across AV detectors.

\begin{figure*}[t]
    \centering
    \includegraphics[width=0.42\textwidth]{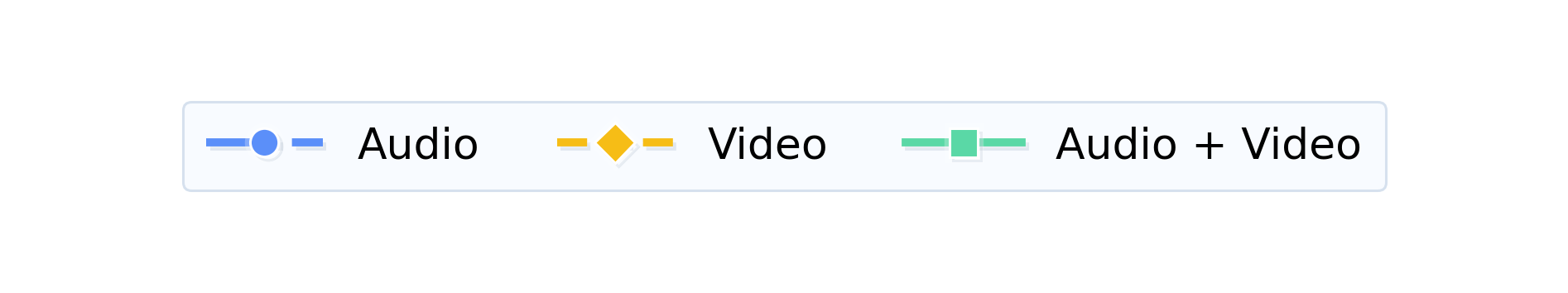}
    \par 
    \begin{subfigure}[t]{0.32\textwidth}
        \centering
        \includegraphics[width=\linewidth]{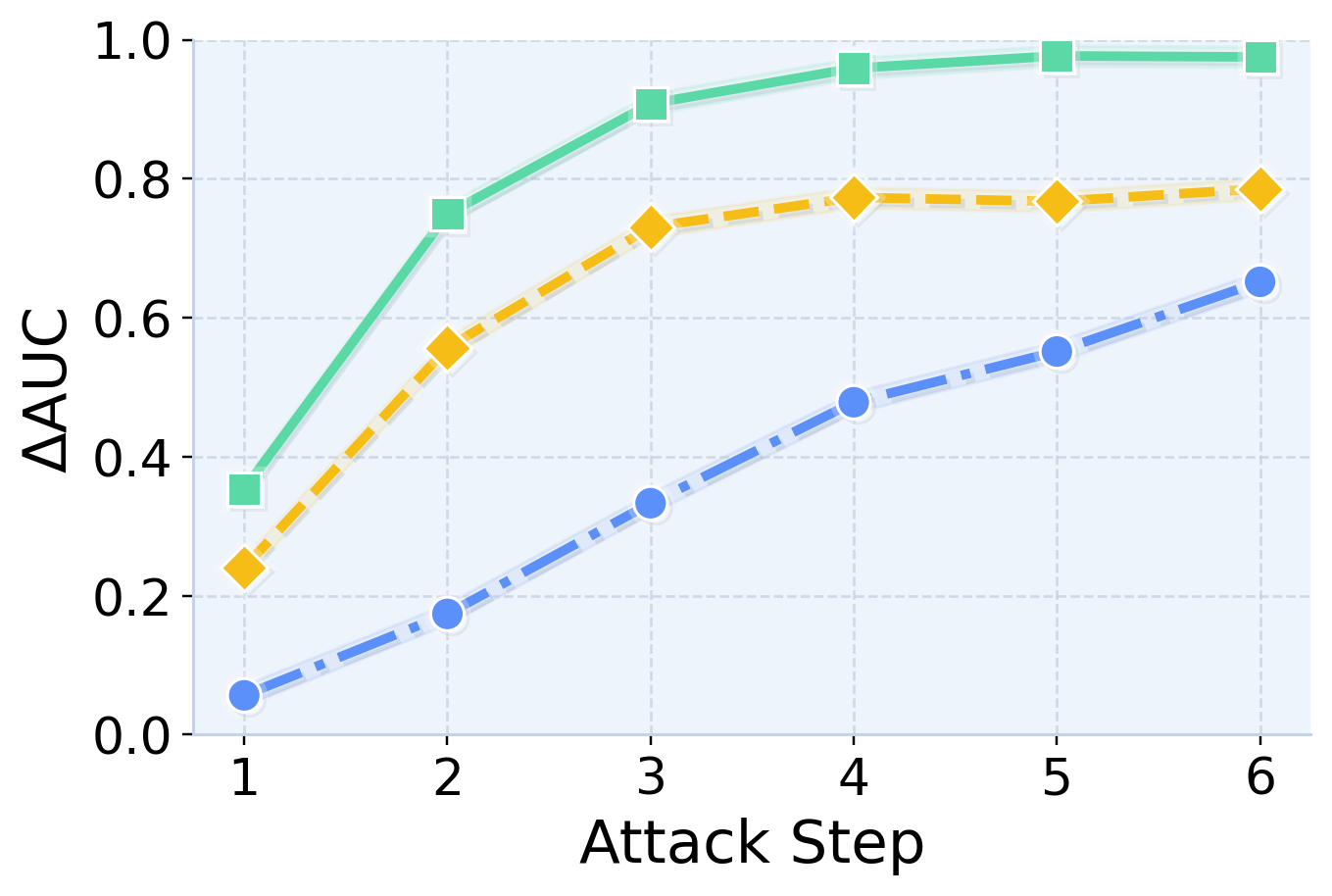}
        \caption{FVFA}
        \label{fig:fvfa-line-chart}
    \end{subfigure}
    \hfill
    \begin{subfigure}[t]{0.32\textwidth}
        \centering
        \includegraphics[width=\linewidth]{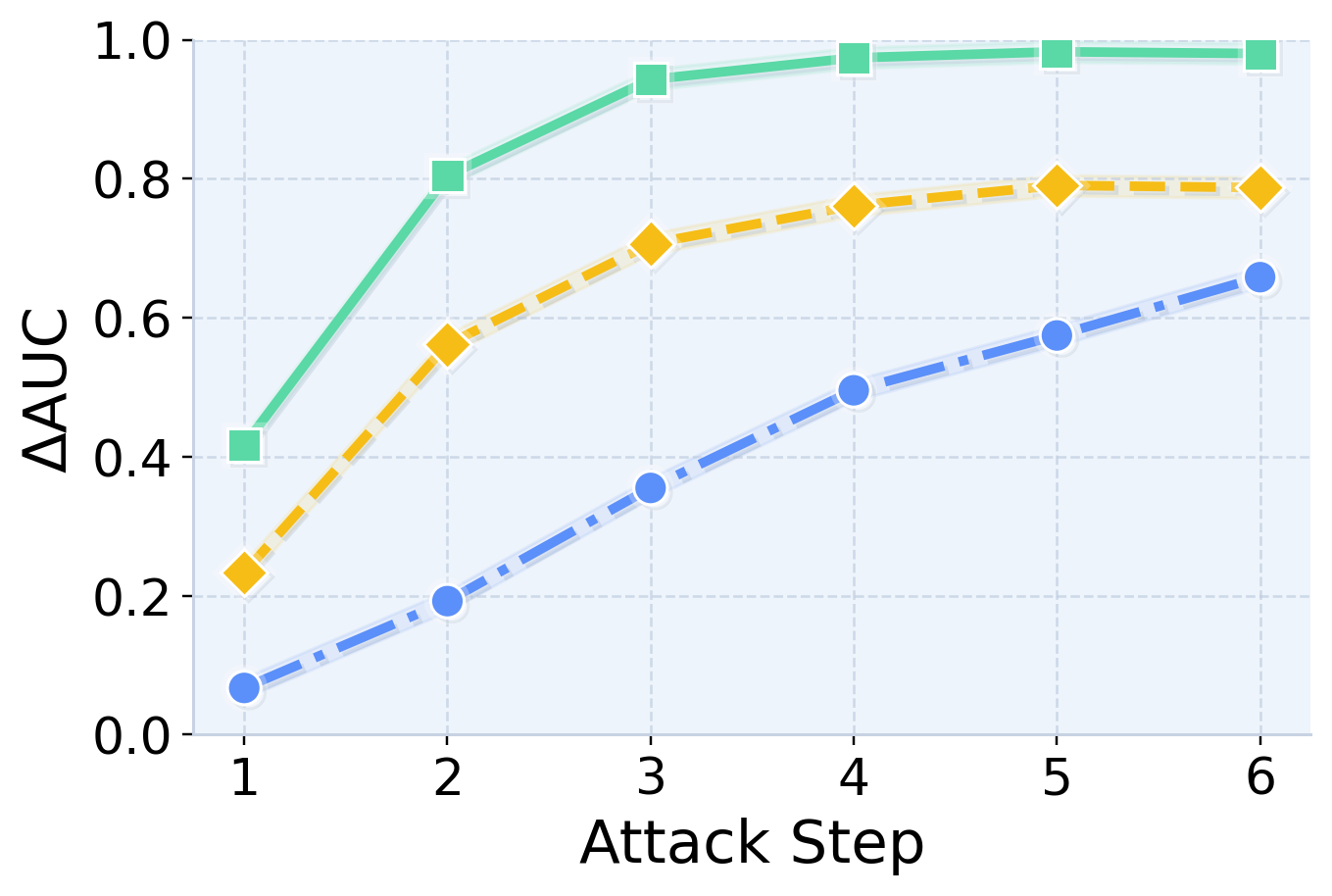}
        \caption{FVRA}
        \label{fig:fvra-line-chart}
    \end{subfigure}
    \hfill
    \begin{subfigure}[t]{0.32\textwidth}
        \centering
        \includegraphics[width=\linewidth]{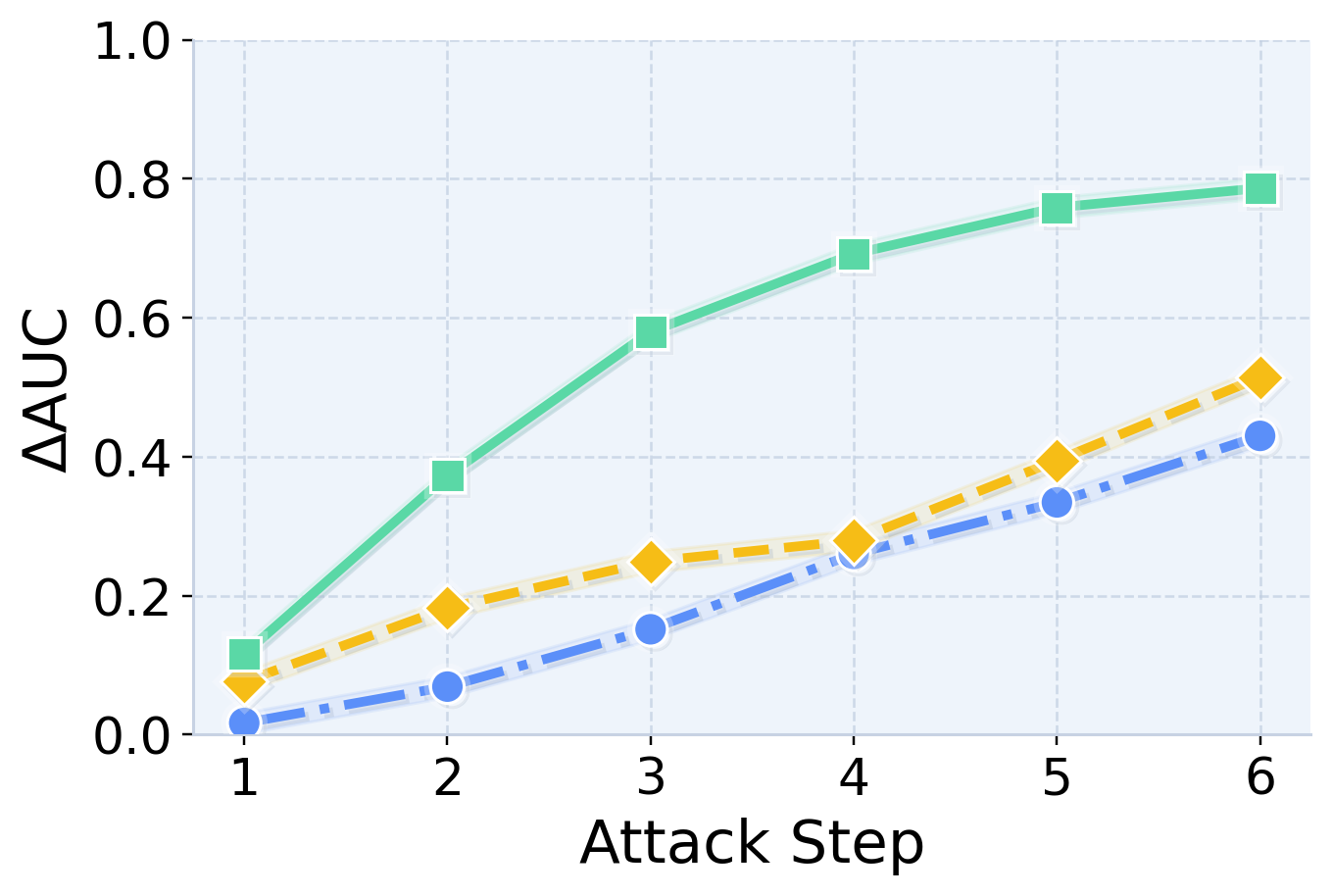}
        \caption{RVFA}
        \label{fig:rvfa-line-chart}
    \end{subfigure}
    \caption{Effect of optimization steps on performance degradation under audio-only, video-only, and joint audio-visual perturbations for FVFA, FVRA, and RVFA.}
    \Description{A centered legend identifies audio-only, video-only, and joint audio-visual perturbations. Three line plots below show detector performance degradation as the number of optimization steps increases from one to six, for FVFA, FVRA, and RVFA.}
    \label{fig:attack-success-rates}
\end{figure*}

  \begin{figure*}[t]
    \centering
    \begin{subfigure}[t]{0.32\textwidth}
      \centering
      \includegraphics[width=\linewidth]{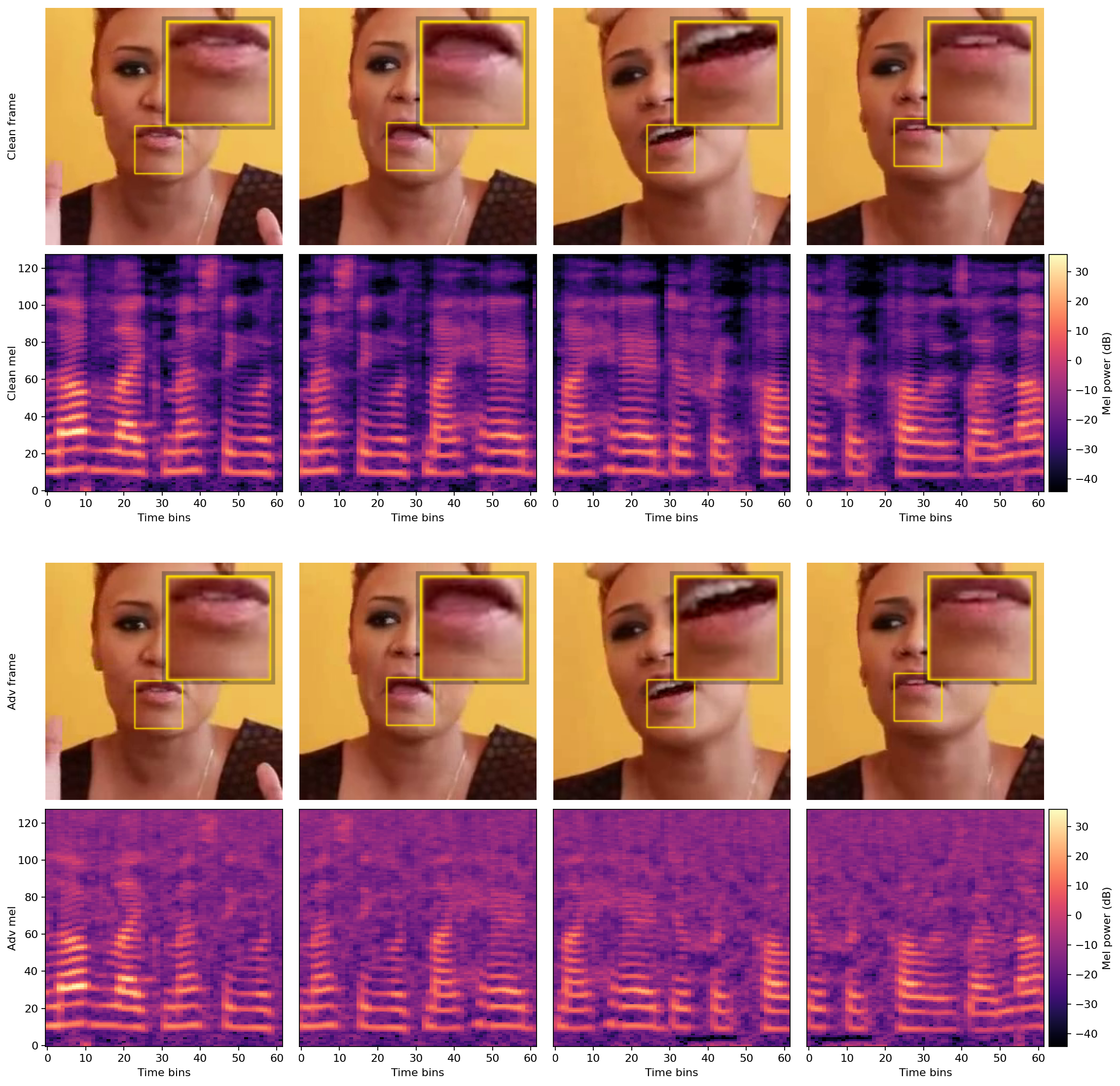}
      \caption{RVFA}
      \label{fig:visual-rvfa}
    \end{subfigure}
    \hfill
    \begin{subfigure}[t]{0.32\textwidth}
      \centering
      \includegraphics[width=\linewidth]{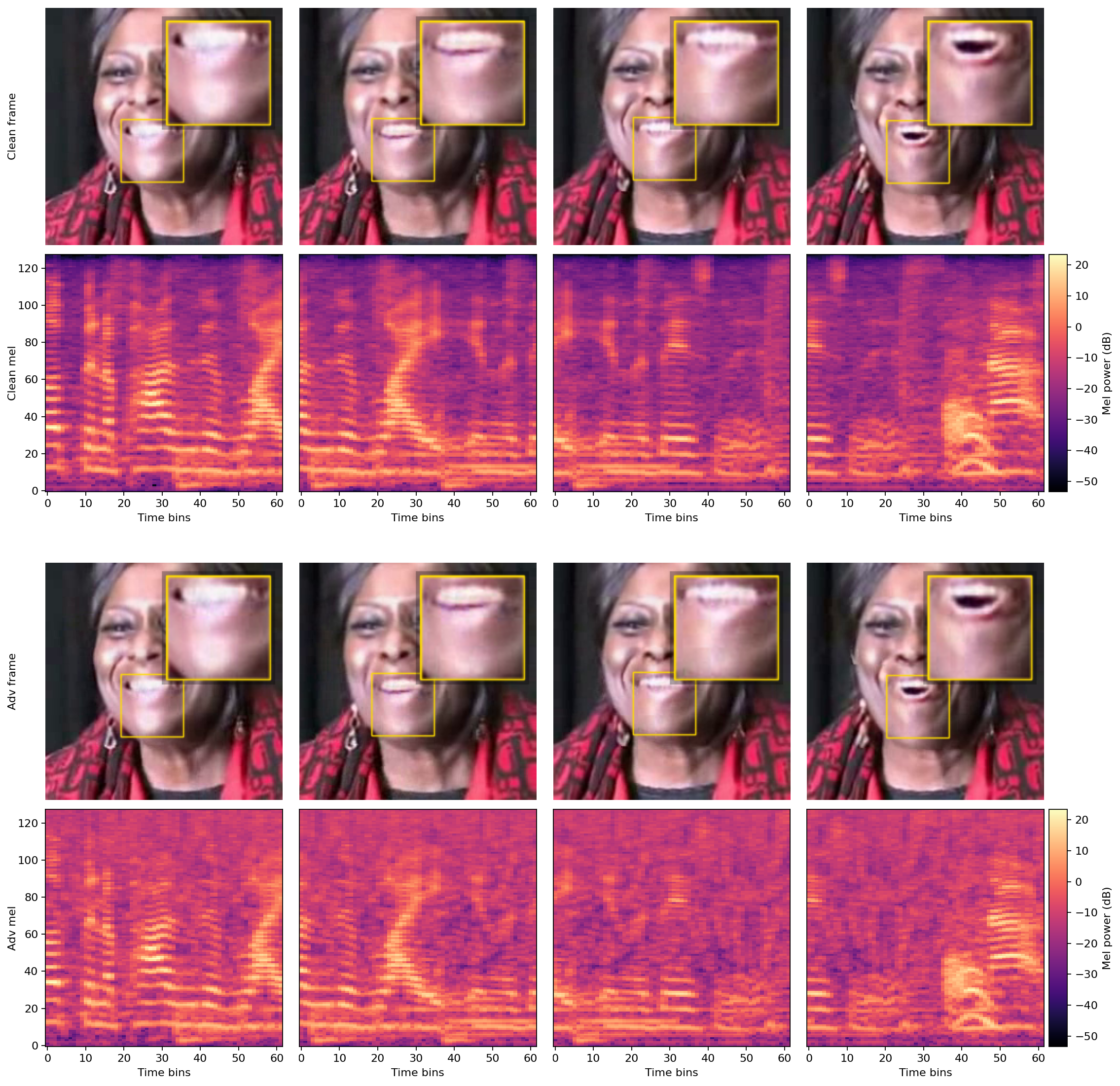}
      \caption{FVRA}
      \label{fig:visual-fvra}
    \end{subfigure}
    \hfill
    \begin{subfigure}[t]{0.32\textwidth}
      \centering
      \includegraphics[width=\linewidth]{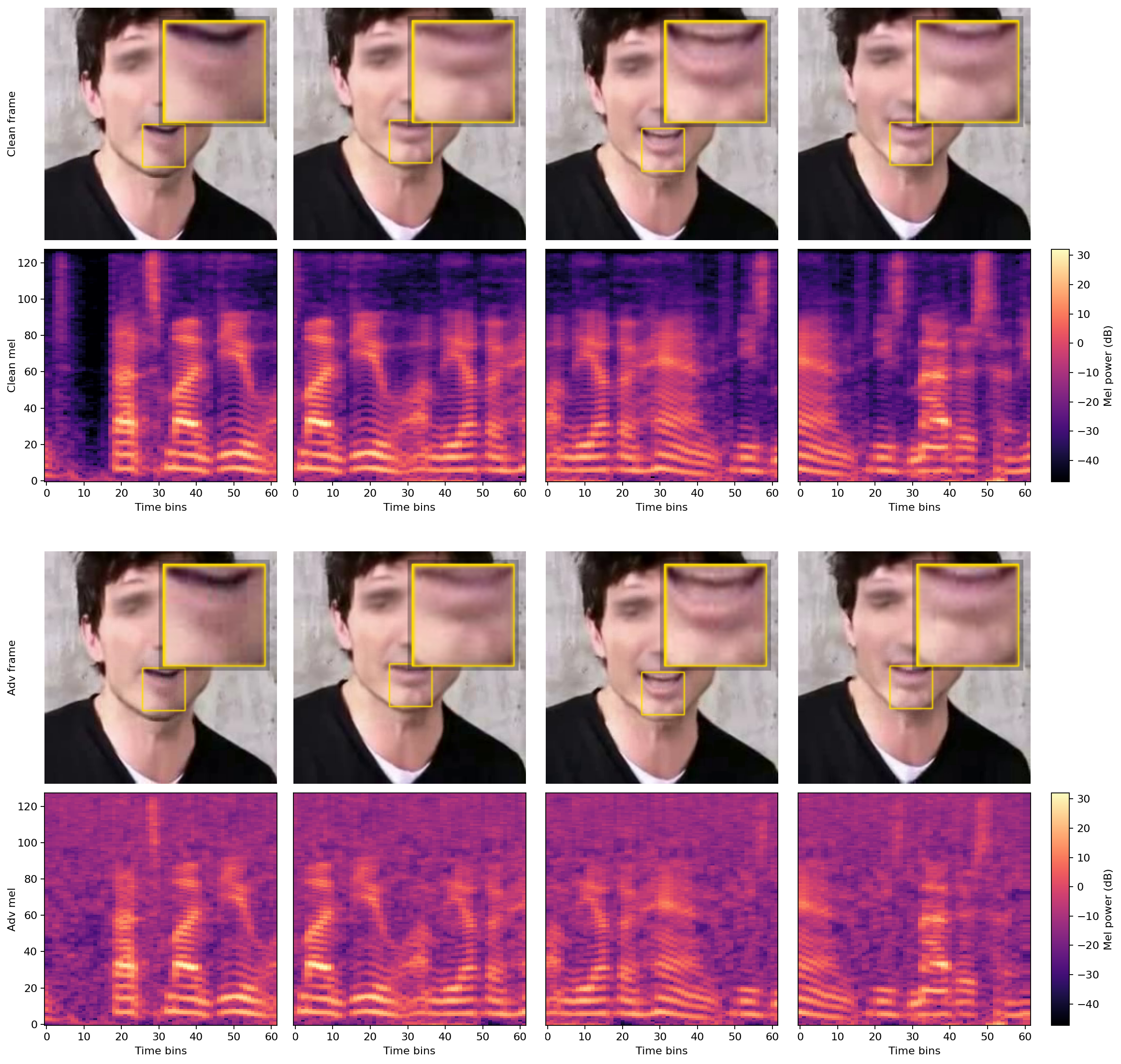}
      \caption{FVFA}
      \label{fig:visual-fvfa}
    \end{subfigure}
    \caption{Visual comparison of clean and adversarial samples under RVFA, FVRA, and FVFA, showing video frames and corresponding mel-spectrograms for assessing perturbation visibility.}
    \Description{Three side-by-side panels compare clean and adversarial video frames and corresponding mel-spectrograms for RVFA, FVRA, and FVFA samples.}
    \label{fig:visual-four-types}
  \end{figure*}

\subsection{Ablation on the Coherence Prior}
Table~\ref{tab:ablation_study} verifies on SpeechForensics~\cite{liang2024speechforensics} that both components of the proposed coherence prior are important. For this ablation, adversarial examples are generated with the AV-HuBERT~\cite{shi2022avhubert} PT-L-L3V2 feature extractor and evaluated on SpeechForensics with PT-B-L3V2. Removing either the center-deviation term $A$ or the entropy term $H$ consistently weakens the attack on RVFA, aggregated FVFA, and FVRA, while the full objective yields the strongest degradation in all three groups. The drop from removing $H$ is particularly visible on RVFA, where $\Delta$AP decreases from $0.3209$ to $0.1973$, suggesting that alignment concentration is especially important when only one modality is forged. Conversely, removing $A$ hurts FVFA and FVRA more strongly in AUC, highlighting the role of temporal center alignment when visual manipulation is present. 

This ablation also matches the motivation of our method. The deviation term penalizes off-center synchronization, whereas the entropy term captures diffuse or ambiguous alignment. Either cue alone is informative, but neither fully characterizes the real-like versus fake-like coherence pattern in Figure~\ref{fig:prior_statistics}. Their combination is therefore both empirically stronger and conceptually better matched to the multimodal shortcut exploited by AV detectors.

\begin{table}[t]
\centering
\caption{Ablation of the proposed cross-modal coherence prior on SpeechForensics.}
\label{tab:ablation_study}
\setlength{\tabcolsep}{4pt}
\small
\resizebox{\columnwidth}{!}{%
\begin{tabular}{l*{6}{c}}
\toprule
\multirow{2}{*}{Setting}
& \multicolumn{2}{c}{RVFA}
& \multicolumn{2}{c}{FVFA}
& \multicolumn{2}{c}{FVRA} \\
\cmidrule(lr){2-3}\cmidrule(lr){4-5}\cmidrule(lr){6-7}
& $\Delta$AP $\uparrow$ & $\Delta$AUC $\uparrow$ & $\Delta$AP $\uparrow$ & $\Delta$AUC $\uparrow$ & $\Delta$AP $\uparrow$ & $\Delta$AUC $\uparrow$ \\
\midrule
w/o $A$ & 0.2284 & 0.1877 & 0.7139 & 0.5130 & 0.5057 & 0.5473 \\
w/o $H$ & 0.1973 & 0.2094 & 0.7420 & 0.5899 & 0.5582 & 0.6220 \\
Full    & 0.3209 & 0.2739 & 0.7874 & 0.6428 & 0.5941 & 0.6885 \\
\bottomrule
\end{tabular}
}
\end{table}
 
\subsection{Effect of Attack Steps}
Figure~\ref{fig:attack-success-rates} studies how detector performance degradation on SpeechForensics~\cite{liang2024speechforensics} evolves with the number of optimization steps. Across all categories, additional steps consistently strengthen the attack in the low-step regime and then gradually saturate, indicating that the coherence objective reshapes AV alignment efficiently with only a few updates. A stable pattern is the ranking among modalities: joint audio-visual perturbation is strongest throughout, followed by video-only and then audio-only. This gap is especially pronounced in FVFA and FVRA, where the AV curve rises sharply and plateaus well above unimodal alternatives. RVFA shows weaker growth overall, suggesting that coherence is harder to manipulate when audio is the only forged modality.

These results confirm that joint AV perturbation is not only strongest at convergence, but also enjoys a consistent advantage from early iterations. This further supports our hypothesis that cross-modal coherence is most effectively disrupted when both modalities are optimized together.

\subsection{Visualization}
Figure~\ref{fig:visual-four-types} presents clean-versus-adversarial visualizations under RVFA, FVRA, and FVFA, including representative video frames and corresponding mel-spectrograms, to examine perturbation perceptibility in both modalities. Across all settings, the perturbations remain difficult to distinguish, suggesting that the attack can degrade detector performance while preserving perceptual quality.

\section{Conclusion}
This paper investigated adversarial robustness in audio-visual deepfake detection from the perspective of cross-modal synchronization. We showed that many AV detectors implicitly rely on a coherence shortcut, namely whether facial motion and speech remain temporally centered and sharply aligned. Based on this observation, we introduced a detector-independent coherence prior derived from AV encoders, combining expected absolute deviation from the temporal center and alignment entropy into a unified coherence score for multimodal attack generation.
 
Experiments showed that optimizing this score alone substantially degrades diverse AV deepfake detectors in a restricted gray-box setting, while remaining effective across manipulation categories and AV-HuBERT~\cite{shi2022avhubert} variants. These results suggest that cross-modal coherence is not only a useful detection cue, but also a shared vulnerability when multimodal forensic models over-rely on synchronization patterns.

More broadly, our findings call for AV detectors that move beyond shortcut-driven synchronization cues and rely on stronger semantic and generative consistency. 

\begin{acks}
This work was supported by the New Generation Artificial Intelligence-National Science and Technology Major Project (Grant No. 2025ZD0123402), the Guangdong S\&T Program (Grant No. 2026B0101100003), the National Natural Science Foundation of China (Grant Nos. 62411540034 and 62441619), and the Shenzhen Science and Technology Program (Grant Nos. CJGJZD20240729141505007 and SYSRD20250529113401002).
\end{acks}

\bibliographystyle{ACM-Reference-Format}
\balance
\bibliography{sample-base}

\end{document}